\pdfoutput=1
\documentclass{article}

\usepackage[main, final]{neurips_2026}

\usepackage[utf8]{inputenc}
\usepackage[T1]{fontenc}
\usepackage{hyperref}
\usepackage{url}
\usepackage{booktabs}
\usepackage{array}
\usepackage{amsfonts}
\usepackage{nicefrac}
\usepackage{microtype}
\usepackage{xcolor}
\usepackage{amsmath}
\usepackage{amssymb}
\usepackage{graphicx}
\usepackage{float}
\usepackage{algorithm}
\usepackage{algpseudocode}

\title{Reversing the Roles of Signal and Noise: Modeling Noise in Astronomical Images without Paired Data}

\author{%
Drew Tufto \\
Massachusetts Institute of Technology \\
\texttt{djtufto@mit.edu} \\
\And
Daniel Muthukrishna \\
Massachusetts Institute of Technology \\
AstroAI, CfA $\mid$ Harvard \& Smithsonian \\
\texttt{danmuth@mit.edu} \\
}

\begin{document}

\maketitle

\begin{abstract}
Many scientific instruments produce structured noise that contaminates the signal of interest and cannot be observed in isolation, ruling out standard supervised denoising. We propose BEAM (Background Estimation via Additive Modeling), a generative framework for modeling complex noise in these settings. As ground truth noise observations are unavailable, BEAM learns a generative model of the clean signal and uses it to score candidate noise estimates by how plausible the underlying signal looks. Score matching on signal data gives the gradient of this likelihood, which drives Langevin dynamics that refine a coarse classical estimate of the noise into a more accurate one. We further show that when metadata governing the noise is known in advance, a separate conditional flow model predicts the noise from that metadata alone, enabling pre-observation forecasting of the noise. We instantiate BEAM on stray light in NASA's Transiting Exoplanet Survey Satellite (TESS), where contamination from the Earth and Moon obscures stellar signals. BEAM produces cleaner stray light estimates than the filtering tool used in current TESS pipelines. Using only spacecraft--Earth--Moon geometry, BEAM also forecasts the stray-light pattern across the TESS observing window for the interstellar comet 3I/ATLAS before the observations were taken; the forecast informed the pointing used by the mission. These results support prospective scheduling of time-critical observations and a path to recovering faint signals that current pipelines discard.
\end{abstract}

\section{Introduction}
\label{sec:intro}

Modern astronomical surveys rely on automated image-processing pipelines to extract signals from large volumes of data. A persistent issue is that the noise corrupting these images is often not simple to model. It can be spatially structured, tied to the instrument or observing geometry, and mixed with the physical signal at similar scales. Classical denoising methods based on analytic point-spread functions, Gaussian noise assumptions, or spatial filtering are not well matched to this type of contamination. They can remove broad structure, but they also risk removing the signal we care about \citep{huang2020, kunimoto2022quick, irwin1985}.

We consider an additive observation model
\begin{equation}
\label{eq:additive}
Y = X + S,
\end{equation}
where $Y$ is the observed image, $X$ is spatially structured noise, and $S$ is the underlying signal, with $X \perp S$. The setting we target is unpaired. We do not observe isolated samples of $X$, and therefore do not have paired examples of a corrupted image and its true noise field. Instead, we assume access to samples of clean or nearly clean examples of $S$, together with a coarse estimate $\hat{x}_0$ of the noise obtained from a classical method. The goal is to improve on $\hat{x}_0$ while preserving the signal. Throughout, ``noise'' refers to this additive, spatially structured contamination, not instrumental noise in general. Other sources of corruption, such as fixed-pattern noise, saturation, and cosmic rays, are handled upstream in calibration and are not what BEAM targets.

The useful asymmetry is that the signal is easier to sample than the noise, which is a reversal of the conventional generative-modeling setup, where prior work has learned a score over the noise itself \citep{legin2023slic}. If we learn the density of clean signals, $p_S$, then the additive model converts this density into a likelihood over a candidate noise estimate:
\begin{equation}
\label{eq:likelihood}
\mathcal{L}(x; y_{\mathrm{obs}}) \triangleq p_{Y|X}(y_{\mathrm{obs}} |x) = p_S(y_{\mathrm{obs}} - x),
\end{equation}
where we use $\mathcal{L}(\cdot; y_{\mathrm{obs}})$ to emphasize that our setup allows us to implicitly learn a function over noise candidates $x$, with the observed data held fixed. In words, a candidate noise field is plausible if subtracting it from the observation leaves a residual that looks like a clean signal. We therefore train a score-based generative model on clean signal images and use the score evaluated at the residual to refine $x$. Langevin dynamics initialized at $\hat{x}_0$ gives a natural way to sample refined noise estimates instead of producing only a single deterministic correction.

\begin{figure}[t]
    \centering
    \vspace{-1.0em}
    \includegraphics[width=0.9\linewidth]{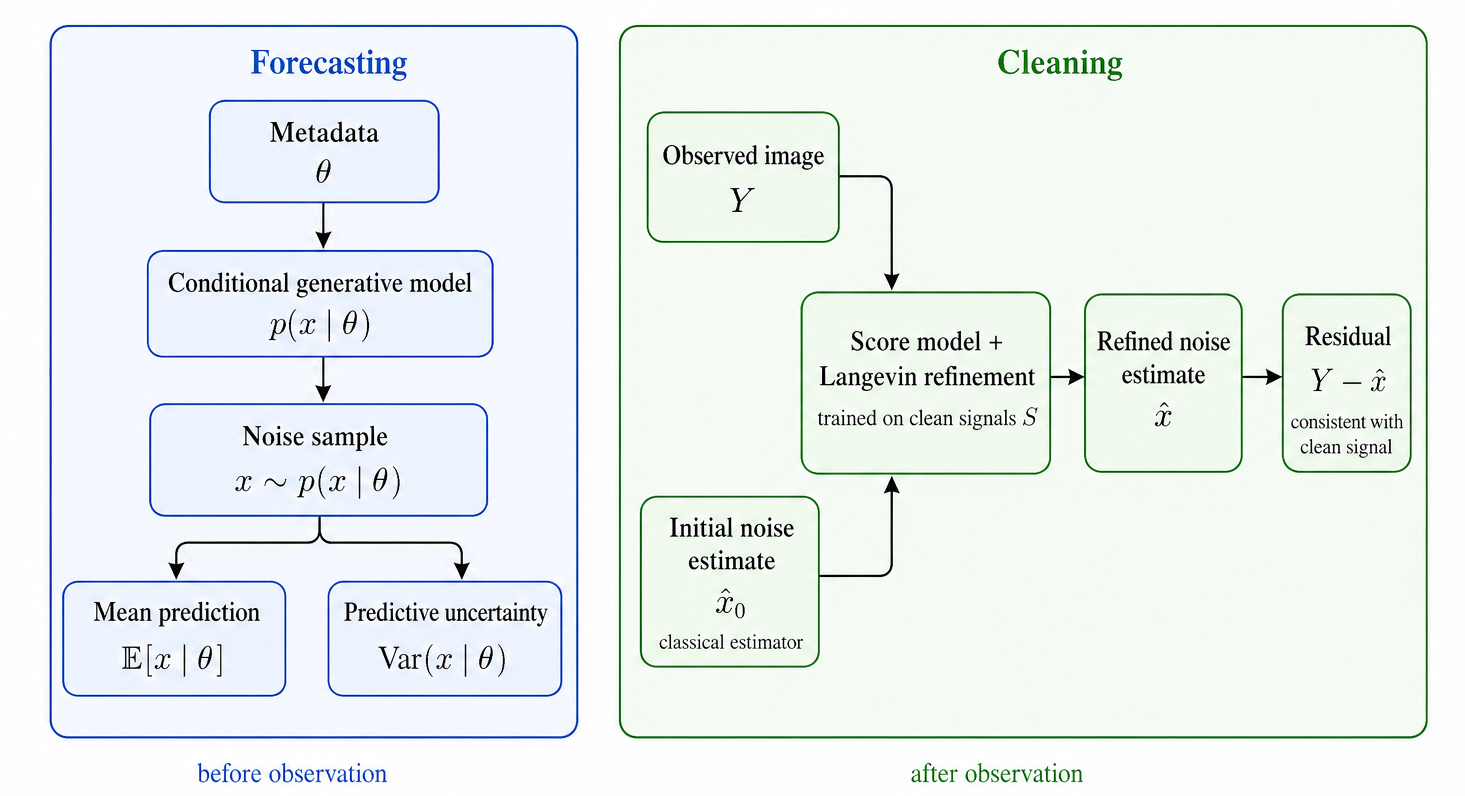}
    \caption{\textbf{BEAM overview.}
BEAM addresses two complementary tasks for structured noise modeling. The forecasting model uses physical metadata to predict the coarse noise structure before observation. The cleaning model refines a noise estimate from an observed mixture of signal and noise, using a likelihood learned from clean signal examples rather than isolated noise observations.}
    \label{fig:overview}
\end{figure}

This same setting also motivates forecasting. In many instruments, the structured noise is not arbitrary. It is driven by metadata such as viewing geometry, instrument state, or observing conditions. If those variables are known before an observation, then a generative model can predict the expected noise before the image is acquired, along with a quantitative uncertainty. This is useful for assessing whether a future observation is likely to be usable, particularly for moving or time-limited targets where missed exposures cannot be retaken. Figure~\ref{fig:overview} portrays both uses of the framework.

We instantiate this framework on stray light in NASA's Transiting Exoplanet Survey Satellite (TESS) \citep{ricker2015}. TESS releases full-frame images used by downstream pipelines that have produced thousands of exoplanet candidates and light curves for millions of stars \citep{huang2020, kunimoto2022quick}. Stray light from the Earth and Moon reflects through the TESS camera optics and contaminates astrophysical signal at similar spatial scales, but is never observed in isolation. Clean star fields, by contrast, are abundant whenever both bodies are below the TESS sunshade. Stray light is also fundamentally geometric, driven by the relative positions of the spacecraft, Earth, and Moon, so the metadata-only forecasting setting applies naturally. We demonstrate the forecasting use on the recent TESS observing window of the interstellar comet 3I/ATLAS, a time-critical target observable only briefly before exiting the solar system permanently.

We make the following contributions:
\begin{itemize}
\item \textbf{Framework for unpaired structured-noise problems.} We propose BEAM (Background Estimation via Additive Modeling), a framework for problems in which the structured noise corrupting an observation cannot be observed in isolation. We learn a score over clean signal data and combine it with the additive observation model to either (i) refine a coarse noise estimate post-observation via Langevin dynamics, or (ii) condition on physical metadata to forecast noise before any image is acquired. In contrast to prior work that learns a score over the noise itself \citep{legin2023slic}, we exploit the fact that the signal is the side that can be sampled cleanly.

\item \textbf{TESS instantiation.} On TESS full-frame images, BEAM produces cleaner signal estimates than the current spatial filtering tool used in the TESS pipeline, improving photometric bias and precision on known stars.

\item \textbf{Real-world forecasting demonstration.} Using only spacecraft--Earth--Moon geometry, we forecast stray light contamination ahead of observation and demonstrate this capability on the interstellar comet 3I/ATLAS's observation window, where BEAM directly informed the NASA TESS mission's pointing during this window. To our knowledge, this was the first time forecasting of a telescope's scattered-light pattern has been used to inform a real observation.

\end{itemize}

\section{Related Work}
\label{sec:related}

\paragraph{Likelihood-based inverse problems and generative models.}
Generative models have been increasingly applied to inverse problems in imaging. Many approaches combine a learned prior with a likelihood term during inference \citep{chung2023dps,kawar2022,song2022solving}. In astrophysics, \citep{adam2022} use a score-based prior over galaxy morphologies to reconstruct source galaxies from gravitationally lensed observations. Closer to our setting is \citep{legin2023slic}, which replaces an analytic noise model with a learned likelihood for scientific imaging inverse problems. We use the same broad idea that a score model can provide a likelihood gradient, but operate in the complementary regime where noise samples are unavailable but the clean signal is the component available for training.

\paragraph{Score-based generative models and flow matching.}
Score-based generative models learn the gradient of the log-density $\nabla_x \log p_t(x)$ across a family of progressively noised distributions and generate samples by simulating a reverse-time SDE \citep{ho2020,song2021sde}. Training is typically done via denoising score matching, which sidesteps the intractable normalization constant by regressing the score against noise added to clean data. Flow matching \citep{lipman2023} and stochastic interpolants \citep{albergo2023} take a related but more general view, learning a vector field that transports a tractable base distribution to the data distribution along a prescribed interpolation path, often yielding faster inference than reverse-diffusion sampling. We use these tools in different parts of BEAM. The score model supplies the likelihood gradient required by Langevin refinement during cleaning, where direct access to $\nabla_s \log p_S$ is essential. Flow matching provides the conditional sampler for prediction, where efficiency and conditioning on metadata matter more than gradient access at inference.

\paragraph{Likelihood sampling with Langevin dynamics.}
Langevin dynamics provide a way to sample from a distribution when its score is available. Given a target density $\pi(x)$, the overdamped Langevin diffusion follows the gradient $\nabla_x \log \pi(x)$ while adding Gaussian noise, so that its stationary distribution is $\pi$. In practice, this process is usually simulated with the unadjusted Langevin algorithm (ULA), an Euler--Maruyama discretization that alternates between a score step and a noise injection step \citep{roberts1996}. Score-based generative models supply this gradient directly, and prior work has combined a learned score with Langevin sampling to solve inverse problems where the likelihood is intractable to normalize \citep{song2019, song2021sde}.

\paragraph{Other unpaired denoising approaches.}
Several lines of work address denoising without paired clean/corrupted data under different structural assumptions. Noise2Noise \citep{lehtinen2018n2n} requires two noisy observations of the same underlying signal with independent noise realizations between them. Neither holds for time-series imaging like TESS, where the underlying sky varies frame-to-frame and the stray light is a near-deterministic function of per-frame geometry rather than an independent random draw. Single-image self-supervised methods \citep{krull2019n2v,huang2021n2n,pang2021r2r} avoid paired data via blind spots, neighbor subsampling, or recorruption, but all assume pixel-wise (near-)independent noise -- a poor match for the spatially structured contamination we target. Plug-and-play priors \citep{venkatakrishnan2013pnp,romano2017red} compose a learned signal prior with a parametric noise likelihood, which we lack. BEAM differs from all of these: it treats the noise as the unknown variable and uses the signal prior, evaluated at the residual, as its likelihood gradient under the additive observation model.

\section{Method}
\label{sec:method}
\subsection{Modeling}

We begin with the additive model in Equation~\ref{eq:additive}. The data available for training are not paired clean/noisy examples. Instead, we assume four sources of information:
\begin{enumerate}
    \item observed images $y_i$ that contain both structured noise and signal;
    \item approximate noise estimates $\tilde{x}_i = h(y_i)$ from a classical estimator $h$;
    \item clean signal images $s_j$ sampled from the distribution of $S$.
    \item a prior $p_X$ that encodes the spatial structure of the noise.
\end{enumerate}
Optionally, each observed image may also come with metadata $\theta_i$ that describes the physical conditions which drive the noise. The approximation $\tilde{x}_i$ is not treated as ground truth. It is used because it captures the large-scale structure of the noise well enough to anchor training and inference.

The cleaning problem is to improve an initial estimate $\hat{x}_0 = h(y_{\mathrm{obs}})$ for a new observation $y_{\mathrm{obs}}$. Since $X$ is not observed directly, we do not learn $p_X$ from isolated samples. Instead, we learn $p_S$ from clean signal images and evaluate candidate noise estimates through the residual $y_{\mathrm{obs}}-x$.

\subsection{Clean-signal likelihood}
\label{sec:clean_signal_likelihood}

The additive structure gives
\begin{equation}
\label{eq:general_likelihood}
p_{Y|X}(y|x) = p_S(y-x).
\end{equation}
Taking the gradient with respect to $x$ gives
\begin{equation}
\label{eq:general_score_identity}
\nabla_x \log p_{Y|X}(y \mid x)
= -\nabla_s \log p_S(s)\big|_{s=y-x}.
\end{equation}
Thus, if a model approximates $\nabla_s \log p_S(s)$, it also gives the likelihood gradient for the noise estimate. Intuitively, if the residual after subtracting $x$ does not look like clean signal, then the score tells us how to change $x$ so that it does.

We train a model $s_\phi(u_t,t)$ via denoising score matching \citep{song2021sde} on clean signal patches using a variance-preserving path
\begin{equation}
\label{eq:vp_path}
u_t = t u_1 + \sqrt{1-t^2}\,u_0,
\qquad u_0\sim\mathcal{N}(0,I),
\end{equation}
where $u_1$ is a clean signal patch. The model learns the score of the noisy marginal distribution at each noise level.

\subsection{Langevin refinement}
\label{sec:langevin_general}

For a new observed image $y_{\mathrm{obs}}$, we initialize at $\hat{x}_0=h(y_{\mathrm{obs}})$ and refine the noise estimate with Langevin dynamics on the posterior $p_{X|Y}(x\mid y_{\mathrm{obs}})\propto p_S(y_{\mathrm{obs}}-x)\,p_X(x)$, where $p_X$ is the noise prior. In continuous time,
\begin{equation}
\label{eq:langevin_continuous}
dX_\tau = \nabla_x \log p_{X_\tau|Y}(x_\tau\mid y_{\mathrm{obs}})\,d\tau + \sqrt{2}\,dW_\tau,
\end{equation}
where $W_\tau$ is a standard Wiener process. Using Equation~\ref{eq:general_score_identity}, the update follows the clean-signal score evaluated at the residual, plus the score of the prior. With Euler--Maruyama discretization,
\begin{equation}
\label{eq:langevin_update}
\hat{x}_{k+1}
=
\hat{x}_k
+
\eta\Big[-\nabla_s \log p_S(s)\big|_{s=y_{\mathrm{obs}}-\hat{x}_k}+\nabla_x \log p_X(\hat{x}_k)\Big]
+
\sqrt{2\eta}\,z_k,
\qquad z_k\sim\mathcal{N}(0,I).
\end{equation}
Some priors instead restrict the noise to a family $x=Uw$, where $U$ is a fixed linear map. In that case we run the same update on $w$. By the chain rule, the likelihood term becomes $-U^\top\nabla_s\log p_S(s)\big|_{s=y_{\mathrm{obs}}-Uw}$, and the estimate is $\hat{x}=U\hat{w}$.

Under standard regularity conditions, the iteration is a ULA discretization whose stationary distribution is the posterior \citep{roberts1996}, so $\hat{x}_K$ approaches a posterior sample as $K$ grows and $\eta$ shrinks. In practice, the score of $p_S$ itself ($t=1$) is poorly estimated, so we use annealed Langevin dynamics \citep{song2019}, running the update with $s_\phi(\cdot,t_\ell)$ over an increasing ladder $t_1<\dots<t_L<1$. The final target is therefore a slightly smoothed posterior (Algorithm~\ref{alg:annealed}, Appendix~\ref{app:cleaning}).

\subsection{Metadata-conditioned prediction}
\label{sec:metadata_prediction}

When metadata $\theta$, describing the physical conditions controlling the noise, exists, we also train a conditional generative model for prediction. The goal is to model
\begin{equation}
\label{eq:conditional_prediction}
p_{X|\theta}(x\mid \theta),
\end{equation}
using approximate targets $\tilde{x}_i=h(y_i)$. This is not a post-observation correction method. It is a way to estimate the expected noise before the image is available, using only metadata known in advance.

We use conditional flow matching \citep{lipman2023}. Let $x_0\sim \mathcal{N}(0,I)$ and let $x_1$ be an approximate noise target. With the optimal transport path
\begin{equation}
\label{eq:ot_path}
x_t = t x_1 + (1-t)x_0,
\end{equation}
a network $v_\psi(x_t,t,\theta)$ is trained to predict the conditional vector field by minimizing
\begin{equation}
\label{eq:flow_loss}
\mathcal{L}_{\mathrm{flow}}
=
\mathbb{E}_{t,x_0,x_1}\left[\|v_\psi(x_t,t,\theta)-(x_1-x_0)\|^2\right].
\end{equation}
At inference, integrating this vector field from $t=0$ to $t=1$ produces a sample from the predicted noise distribution conditioned on $\theta$ \citep{lipman2023}.

\section{Application to TESS Stray Light}
\label{sec:tess}

\subsection{TESS data and stray light}

TESS observes the sky with four wide-field cameras and releases full-frame images (FFIs) at cadences that have evolved across the mission. Observations are organized into roughly 27-day sectors, each consisting of two orbits during which the Earth--Moon--camera geometry varies systematically. These images are used by downstream photometric pipelines, but they are frequently contaminated by stray light from the Earth and Moon.  The intensity and spatial structure of this stray light depend on the relative positions of the Earth, Moon, and spacecraft, together with the optical geometry of the camera. A perfect ray-tracing model would in principle solve this problem, but such a model is not available at the necessary fidelity. 

\begin{figure}[t]
    \centering
    \vspace{-0.5em}
    \includegraphics[width=\linewidth, height=0.2\textheight, keepaspectratio]{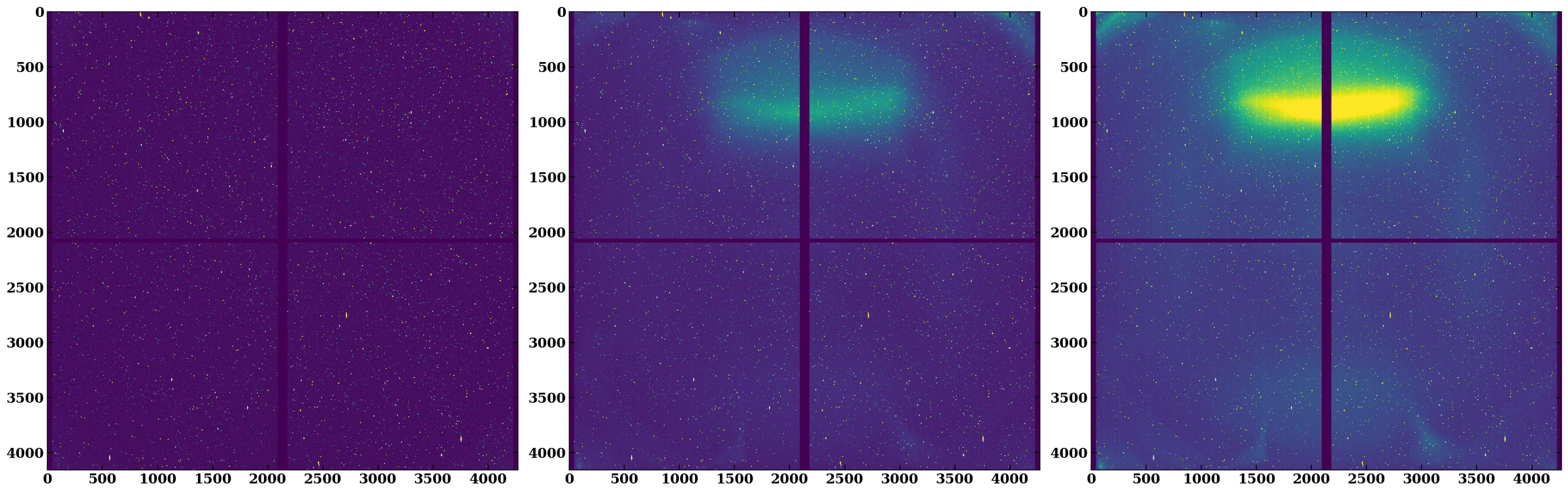}
    \caption{\textbf{Stray light contamination in TESS full-frame images.} Left: a clean image with Earth and Moon below the sunshade. Middle: a contaminated image with moderate stray light. Right: a contaminated image showing large-scale stray light structure overlapping with astrophysical sources. All images are taken from the same orbit but have drastically different noise structures.}
    \label{fig:problem}
\end{figure}

Figure~\ref{fig:problem} shows the basic setting. The stray light is large-scale and structured, but it overlaps with stars and compact sources. This makes simple filtering imperfect. The filter captures the broad light structure, but point-source flux can leak into the stray light estimate.

Existing TESS stray-light removal methods mostly operate after the image has been observed. They include spatial filtering methods that remove broad structure \citep{irwin1985}, local background estimates from nearby pixels around each target \citep{huang2020}, and regression-based corrections that use pixels away from the target as indicators of contamination \citep{lightkurve}. These methods are effective for large-scale trends, but they can absorb stellar flux into the stray-light estimate when the two overlap in scale and intensity. NASA's official light-curve
pipeline (SPOC) \citep{2016SPIE.9913E..3EJ} sidesteps the problem by excluding scattered-light cadences wholesale, but real signals are then lost: the transit of HD~332231~b was hidden by these exclusions and recovered only after radial-velocity monitoring~\citep{Dalba2020}. In BEAM, these filtering tools are not discarded. They provide the initial estimate that anchors the Langevin refinement, while the learned clean-signal likelihood corrects the part of the estimate where filtering is least reliable.

\subsection{Data construction}
\label{sec:data}

The central difficulty is that isolated stray light images are not available. If they were, the problem could be posed as a supervised regression problem. Instead, we construct approximate stray light targets and use independently selected clean astrophysical images.

\paragraph{Approximate stray light targets.}
For prediction, we need examples of stray light patterns paired with geometry. We construct these by applying a median filter followed by background subtraction to observed TESS images. The median filter suppresses point sources while preserving the broad stray light structure, yielding an approximation of $x$ that may retain faint stellar residuals or miss the true intensity exactly but captures the spatial structure needed to learn the geometry-to-light mapping. For many settings, the approximate shape and severity of the light are extremely relevant quantities.

Because stray light varies smoothly across the image, we  downsample these targets with a block median before training the prediction model. Further preprocessing details are given in Appendix~\ref{app:preprocess}.

\paragraph{Clean astrophysical images.}
For cleaning, we need samples from $p_S$. We identify clean images as those where the Earth and Moon are below the TESS sunshade by at least $5^\circ$. These images contain the astrophysical signal we want to preserve, without strong stray light contamination. 
\subsection{Geometry for prediction}

We describe the Earth's and Moon's positions relative to TESS using a 12-parameter vector
\begin{equation}
\theta = \big(\phi_{E}^{\mathrm{shade}},\; \phi_{E}^{\mathrm{cam}},\; \phi_{M}^{\mathrm{shade}},\; \phi_{M}^{\mathrm{cam}},\; \alpha_{E}^{\mathrm{shade}},\; \alpha_{E}^{\mathrm{cam}},\; \alpha_{M}^{\mathrm{shade}},\; \alpha_{M}^{\mathrm{cam}},\; 1/d_E,\; 1/d_M,\; 1/d_E^2,\; 1/d_M^2\big),
\end{equation}
where $\phi$ and $\alpha$ are azimuths and elevations relative to the sunshade and camera, and $d$ denotes distance. The inverse distance terms encode angular size, while the inverse squared terms encode intensity falloff.

\subsection{BEAM implementation}
\begin{figure}[t]
    \centering
    \vspace{-1.5em}
    \includegraphics[width=\linewidth]{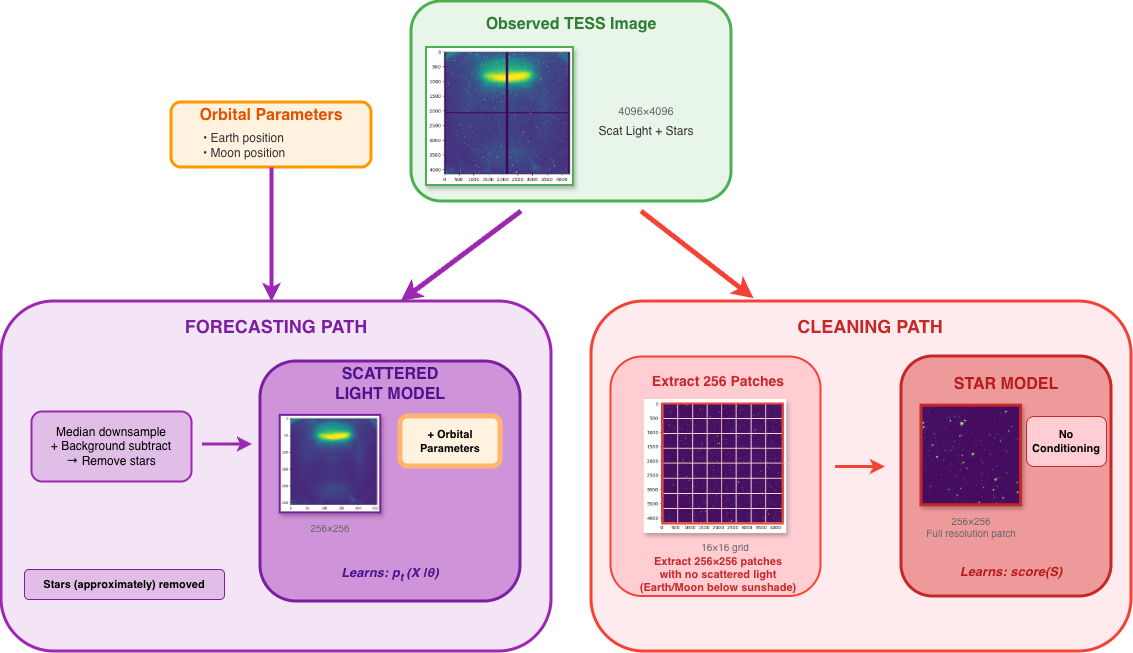}
    \vspace{0.5em}
    \caption{\textbf{BEAM training pipelines.} Both models are trained on data derived from observed TESS full-frame images. \emph{Forecasting (left):} median filtering and background subtraction produce approximate stray light targets, which are paired with Earth/Moon orbital parameters to train a conditional flow model $p_t(X \mid \theta)$. \emph{Cleaning (right):} $256 \times 256$ patches are extracted from frames where the Earth and Moon are below the sunshade and used to train an unconditional score model on the clean signal distribution.}
    \label{fig:prediction_pipeline}
\end{figure}

Figure~\ref{fig:prediction_pipeline} summarizes the training pipelines for both BEAM models. Both use a U-Net backbone \citep{unet}. The forecasting model utilizes classifier-free guidance at inference time \citep{ho2022classifierfreediffusionguidance}. For cleaning, we take $x=Uw$, where $U$ upsamples a coarse grid to full resolution, since stray light varies smoothly. The chain is initialized from the median-filtered estimate, and the score model is evaluated on $256\times256$ tiles of the full-resolution residual. Further architecture and training details are given in Appendix~\ref{app:arch}.

\section{Experiments}
\label{sec:experiments}

We evaluate BEAM on TESS full-frame images using a temporal split by orbit. This split tests whether the models generalize to new observing geometries rather than interpolating between nearby frames from the same orbit.
The first set of experiments tests geometry-based forecasting, and the second tests post-observation cleaning.

\subsection{Stray light prediction}

We compare BEAM against a learning-based CNN baseline trained with the same geometric conditioning, data, and train/test split. This comparison tests how much of the stray-light structure can be recovered from geometry alone. We additionally show estimates from Nebuliser \citep{irwin1985}, a post-hoc background estimator used in the TESS pipeline that approximates the smooth background by median-filtering the observed image at a fixed spatial scale, as a reference for the spatial structure of stray light in each image.

\begin{figure}[t]
    \centering
    \includegraphics[
    width=0.9\linewidth,
    height=0.6\textheight,
    keepaspectratio,
    trim=0 0 0 60,  
    clip
]{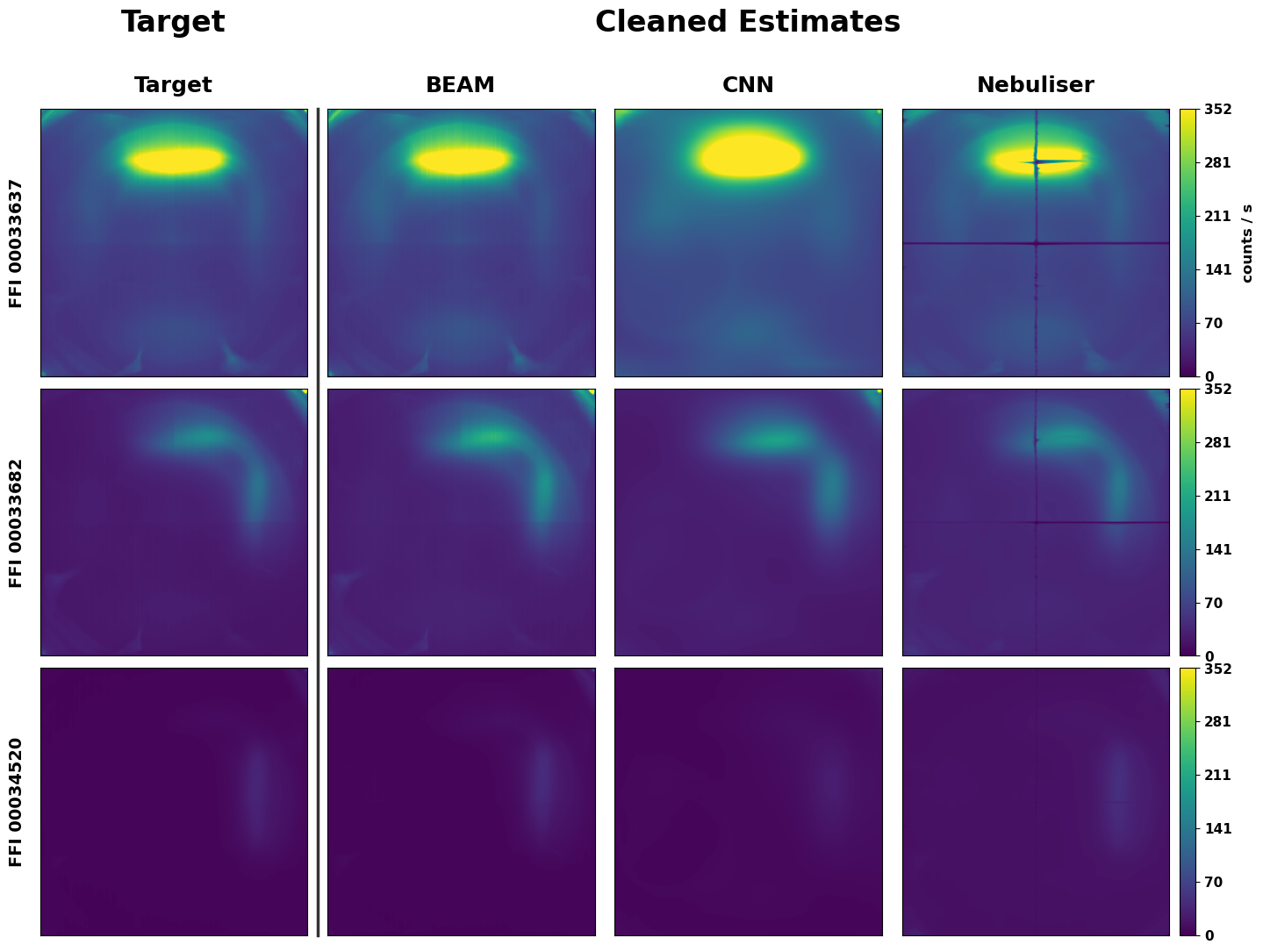}
    \vspace{0.5em}
    \caption{\textbf{Stray light prediction across light severity.} Columns show the BEAM prediction, CNN prediction, and approximate target for held-out test images spanning different contamination levels. The rightmost column shows the Nebuliser estimate for the same FFI obtained after observation.  }
    \label{fig:prediction_qual}
\end{figure}

Figure~\ref{fig:prediction_qual} shows representative predictions on held-out images ranging from mild to severe stray light. The CNN baseline recovers the broad location of the contamination, but tends to produce smoother predictions and misses sharper changes in the light pattern. BEAM better follows the spatial support and intensity variation of the stray light across different geometric configurations. 

\begin{figure}[t]
    \centering
    \includegraphics[width=\linewidth, height=0.4\textheight, keepaspectratio] {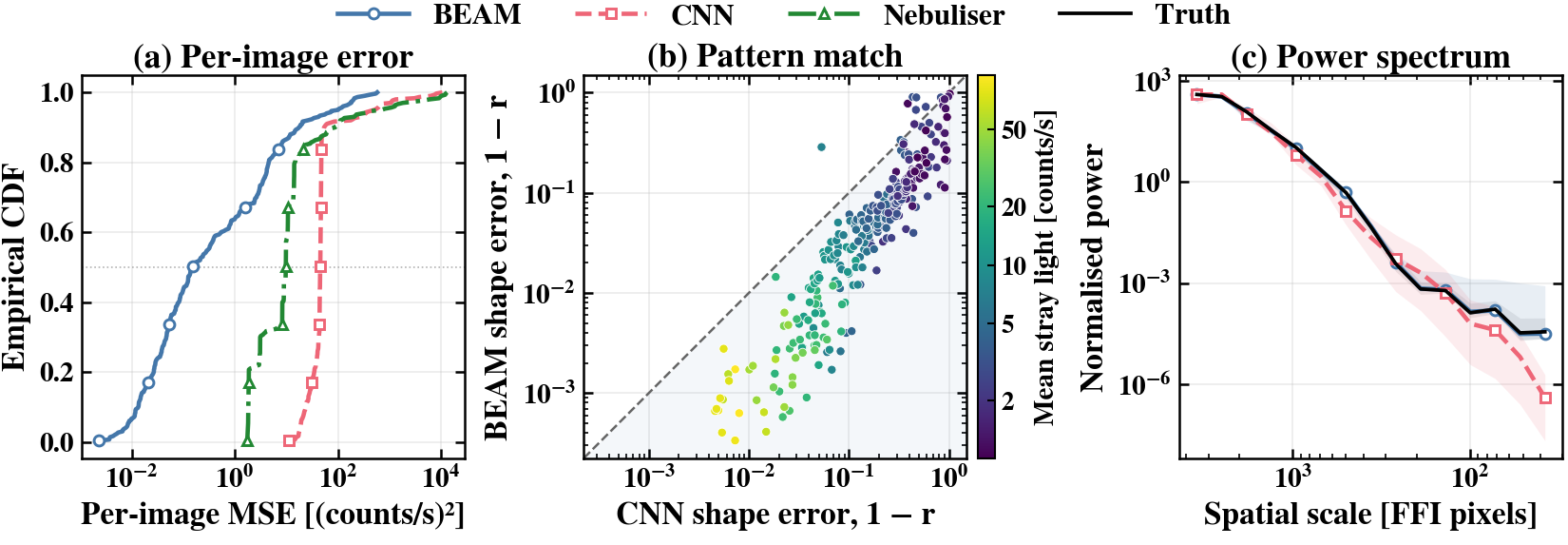}
    \caption{\textbf{Quantitative comparison of learned forecasting methods.} Plot (a) shows prediction error on the held-out test set for BEAM and baseline methods. Curves farther left indicate lower error. Plot (b) shows the shape error between each model's output and the ground truth. Points below the dotted line indicate samples where BEAM's generation has lower shape error than the CNN output of the same geometry. Plot (c) plots the median power spectrum of each method, along with the $16$th-$84$th percentiles.}
    \label{fig:prediction_ecdf}
    \vspace{-0.5em}
\end{figure}

Figure~\ref{fig:prediction_ecdf}(a) shows the empirical CDF of per-image MSE across the held-out test set. BEAM reaches each percentile at a lower error than the CNN baseline, indicating that the geometry-to-light mapping is learnable and that the conditional generative model better captures the variation in stray light structure across orbits. The remaining two plots of Figure~\ref{fig:prediction_ecdf} show the shape error between each method's estimate and the ground truth (b) and the power spectrum of each method (c). The shape error is computed $1-r$, where $r$ is the per sample Pearson coefficient between a predicted sample and its corresponding ground truth. From the test set in (b), BEAM produces lower error in $97\%$ of its samples compared to the CNN. Furthermore, (c) shows that the power spectrum of BEAM outputs more closely matches that of the ground truth, whereas the CNN output loses power at finer scales, validating the blurred CNN shapes seen in Figure~\ref{fig:prediction_qual}.

\subsection{3I/ATLAS}
\label{sec:atlas}
\begin{figure}[t]
    \centering
    \vspace{-1.0em}
    \includegraphics[width=\linewidth]{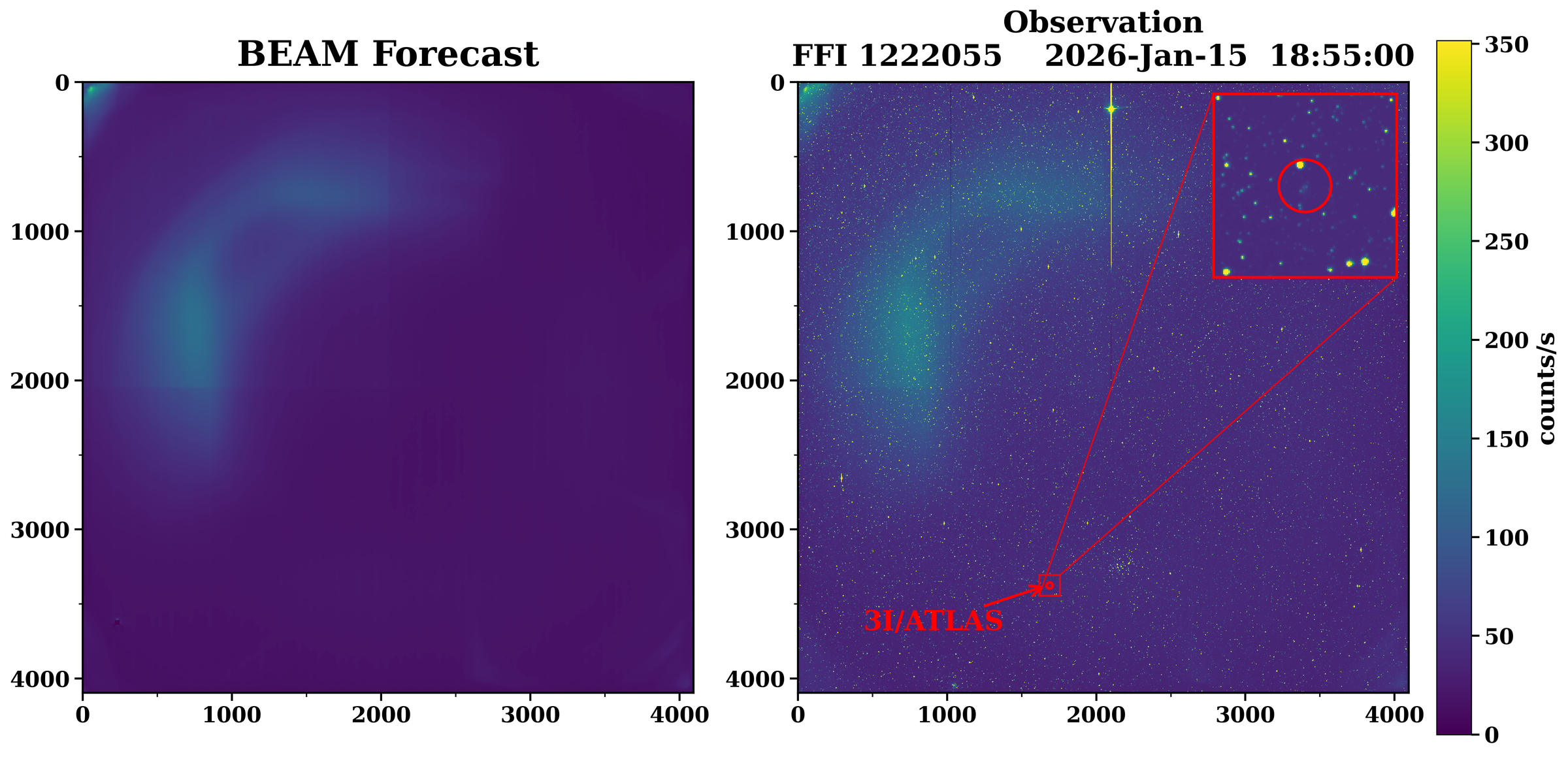}
    \vspace{-1.5em}
    \caption{\textbf{3I/ATLAS stray light forecast.} Left: BEAM's forecast of the stray-light pattern for a representative configuration in the 3I/ATLAS window, produced from geometric metadata alone before the observations. Right: the full-frame image acquired at that geometry, with the comet's track and position marked. The forecast matches the acquired image in shape and intensity, and the pointing was chosen so that the comet avoided the predicted contamination at the top left.}
    \label{fig:atlas_forecast}
    \vspace{-1em}
\end{figure}

We demonstrate the forecasting setting on the TESS observation of 3I/ATLAS, the third confirmed interstellar object to pass through the solar system, discovered in July 2025 by the ATLAS survey \citep{Tonry_2018}. After reaching perihelion in October 2025, the comet remained observable only briefly before exiting the solar system permanently, so exposures during the TESS window could not be retaken. This was a NASA-directed observation that interrupted the normal TESS survey from 15th-22nd January 2026 (Sector 1751). Before the window opened, we provided the mission with BEAM forecasts of the stray-light pattern for the candidate pointings, produced from spacecraft--Earth--Moon geometry alone. The pointing adopted for the observation was chosen so that the comet's track avoided the predicted contamination region (top left of Figure~\ref{fig:atlas_forecast}). To our knowledge, this was the first use of scattered-light forecasting to plan a telescope's observation.

Figure~\ref{fig:atlas_forecast} compares the geometry-only forecast for a representative configuration in the TESS observation window with the real observation acquired at that same geometry seen months later. From spacecraft--Earth--Moon geometry alone, BEAM resolves the spatial extent and approximate intensity of the expected contamination, including whether the predicted stray light overlaps with the target region. The most contaminated regions of the frame had stray light in excess of 300 counts/s. BEAM forecast less than 0.54 counts/s under the selected pointing, and the actual estimated scattered light there was 0.64 counts/s (within a 20-pixel radius of the comet's position), which is consistent with the below-sunshade baseline and well below the typical TESS sky background. This placed 3I/ATLAS in a region with about 470× less stray light than the brightest part of the frame.

\subsection{Stray light cleaning}
\label{sec:cleaning_results}
\begin{figure}[t]
    \centering
    \vspace{-1.0em}
    \includegraphics[width=\linewidth, height=0.6\textheight, keepaspectratio]{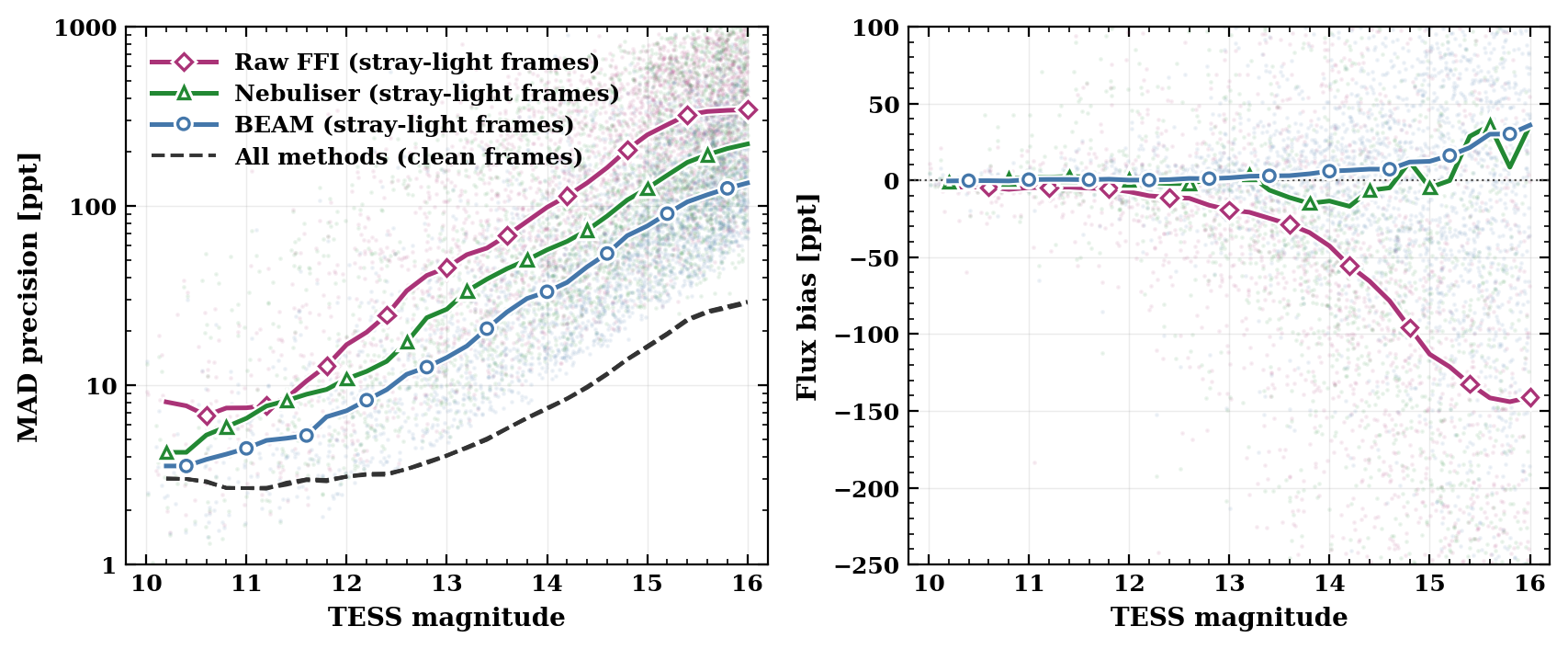}
    \vspace{-1.5em}
    \caption{\textbf{Per-method photometric precision and bias.} We bin the 1,651 stars seen from our test set images by brightness (TESS Magnitude). For each of the stars, we run TGLC photometry with annulus subtraction and plot the median absolute deviation (MAD) and the residual flux for each method, reporting separate (median) curves for estimates from contaminated frames and clean frames. The MAD values are indistinguishable between methods on clean frames, and clean frame bias is $0$ by construction for all methods. Photometry conducted on BEAM images yields the lowest scatter, with comparable bias to Nebuliser. }  
    \label{fig:precision}
\end{figure}

We evaluate cleaning with aperture photometry on 1,651 stars  cross-matched to the TESS Input Catalog (TIC) across 440 stray-light-contaminated frames in our test set. We measure each star's flux before and after subtracting a local background estimated from a surrounding annulus. Subtracting a local background tends to reduce photometric bias, and is standard in the TESS pipeline. However, this step is its own estimator of stray light. Without a local background subtraction, any light left behind from cleaning falls straight into measured flux, so this setting isolates each method's own stray-light removal. Aperture photometry is conducted using TGLC \citep{Han_2023}, an independent light curve product for TESS full frame images that provides both PSF and aperture photometry estimates. We report the median bias against catalog flux and the MAD of the residuals in parts per thousand (ppt) for both the 440 stray-light-contaminated frames and the remaining uncontaminated (clean) frames and their 95\% confidence intervals, shown in Fig.~\ref{fig:precision}, Table~\ref{tab:photometry}.

With a local background subtraction, BEAM improves photometric precision by 36\% compared to Nebuliser and by 
66\% compared to raw images on stray--light-affected frames. BEAM's flux bias is comparable to Nebuliser's in this setting, both significantly improve bias against the raw image. Without the local background, BEAM shows a significant improvement over Nebuliser, reducing bias by 3$\times$ and an even greater 5$\times$ compared to raw FFI's. BEAM also obtains lowest scatter compared to the other two methods.

Even after BEAM's correction, stray-light frames do not reach clean-frame quality. With local background subtraction, BEAM retains a $+8.8$\,ppt bias on contaminated frames, and its scatter is 61.4\,ppt compared to 12.8\,ppt on clean frames, a $4.8\times$ gap (Table~\ref{tab:photometry}), which is a result of other systematics that scale with stray light. This gap is what forecast-informed placement buys: keeping the target out of the stray-light region avoids a precision loss that none of the corrections we tested recover.

\begin{table}[t]
  \centering
  \small
  \caption{Aperture photometry on TESS Sector 30, Camera 3, for stars with
    $10 \le T_{\mathrm{mag}} \le 16$.
    Bias is the median fractional flux error versus the catalog value;
    MAD is the median per-star MAD photometric precision. 
    Brackets give 95\% bootstrap intervals. 
    Clean-frame bias is zero for all methods by construction.
    The top block uses a local background annulus (the setup shown in
    Fig.~\ref{fig:precision}); the bottom block uses a global background only.
}
  \label{tab:photometry}
  \begin{tabular}{lccc}
    \toprule
    & \multicolumn{2}{c}{Contaminated frames} & Clean frames \\
    \cmidrule(lr){2-3} \cmidrule(lr){4-4}
    Method & Bias (ppt) & MAD (ppt) & MAD (ppt) \\
    \midrule
    \multicolumn{4}{l}{\textit{Local background}} \\
    Raw FFI   & $-71.4$ \,[$-83.2$, $-62.5$] & $181.7$ \,[$166.6$, $195.0$] & 13.0 \\
    Nebuliser & $-9.5$ \,[$-22.2$, $+6.5$]   & $96.3$ \,[$90.8$, $101.3$]   & 13.0 \\
    BEAM      & $+8.8$ \,[$+5.4$, $+12.1$]   & $\mathbf{61.4}$ \,[$57.9$, $64.5$] & 12.8 \\
    \midrule
    \multicolumn{4}{l}{\textit{Global background only}} \\
    Raw FFI   & $-213.2$ \,[$-278.5$, $-155.6$] & $700.1$ \,[$628.8$, $775.0$] & 10.7 \\
    Nebuliser & $+130.8$ \,[$+106.5$, $+160.2$] & $89.4$ \,[$81.2$, $98.8$]    & 10.4 \\
    BEAM      & $\mathbf{-42.8}$ \,[$-49.1$, $-35.1$] & $\mathbf{75.9}$ \,[$70.0$, $81.9$] & 10.5 \\
    \bottomrule
  \end{tabular}
\end{table}

\section{Conclusion}
\label{sec:conclusion}

We presented BEAM, a generative framework for modeling structured noise in unpaired scientific imaging settings. The cleaning stage uses clean signal images to define a likelihood over candidate noise estimates, then refines a coarse initialization with Langevin dynamics. The forecasting stage uses metadata to predict structured noise before the image is available. We instantiated this framework on TESS stray light, where isolated stray light images are unavailable but clean star fields, approximate estimates, and geometric metadata are available. On stray-light-contaminated frames, BEAM improves photometric precision by 36\% over Nebuliser and, without local background subtraction, reduces flux bias by $3\times$.

The 3I/ATLAS case study demonstrates BEAM's forecasting capabilities. Months in advance, and from spacecraft--Earth--Moon geometry alone, BEAM forecast less than 0.54 counts/s of stray light at the comet's position under the selected pointing. The observed value was 0.64 counts/s, while the most contaminated regions of the same frame exceeded 300 counts/s. For an interstellar object that will never return, the forecast helped place each irreplaceable observation in a region with minimal stray light. In Figure~\ref{fig:atlas_forecast}, this region contained $470\times$ less contamination than the worst part of the frame.

\paragraph{Limitations and future directions.}
Even after cleaning, BEAM retains a residual flux bias of $8.8$ ppt on stray-light frames (Table~\ref{tab:photometry}). We attribute much of this to TESS systematics outside our additive stray-light model, such as CCD strap features. Incorporating these systematics into our additive model is a natural next step.

More broadly, although BEAM is presented as a general framework for unpaired structured-noise modeling, our experiments are limited to TESS stray light, and transfer to other instruments remains future work. To transfer, the cleaning stage needs only an additive contaminant and a large archive of clean frames. The forecasting stage needs information that largely determines the contamination, and ground-based observing has plenty of it: sky brightness is driven mostly by the Moon and the atmosphere, often computable ahead of time in the same way as the TESS geometry. Ground-based and other targeted telescopes, including space telescopes such as JWST, are an especially good fit for forecasting, because their pointing can be changed in response to a forecast, whereas TESS is mostly locked into its survey pattern. Atmospheric conditions add variability that spacecraft geometry does not have, but a scheduler only needs to know which targets are worth observing and when, not the exact contamination field.

\begin{ack}
We thank Te Han for providing the TGLC code \citep{Han_2023} that made the photometric evaluation possible; Roland Vanderspek for sharing his expertise on TESS and for help obtaining the full-frame images and the Earth and Moon ephemerides; Laurence Perreault-Levasseur and Carolina Cuesta-Lazaro for early discussions that helped shape our methodology; and Joseph Lupo for his earlier work on the initial DDPM-based version of BEAM.

This work acknowledges support from the NASA TESS Guest Investigator Program under grant 80NSSC26K0634 (Cycle 8 program G08187), the MIT Generative AI Impact Consortium (MGAIC), and AstroAI at the CfA. This work makes use of full-frame images calibrated by the TESS Image CAlibrator (TICA) \citep{Fausnaugh2020}, which are also available as High-Level Science Products (HLSPs) on the Mikulski Archive for Space Telescopes (MAST) at \href{https://doi.org/10.17909/t9-9j8c-7d30}{doi:10.17909/t9-9j8c-7d30}. Funding for the TESS mission is provided by NASA's Science Mission Directorate.

\end{ack}

\bibliographystyle{unsrt}
\newpage
\bibliography{references}

\newpage
\appendix
\section*{Appendix}
\addcontentsline{toc}{section}{Appendix}
\section{Code}
\label{app:code}
The implementation of BEAM is available at \url{https://github.com/daniel-muthukrishna/BEAM}. 

\section{BEAM Generations}
\label{app:clean}
\begin{figure}[h]
    \centering
    \includegraphics[
    width=1\linewidth,
    height=0.6\textheight,
    keepaspectratio,
    trim=0 0 0 45,  
    clip
]{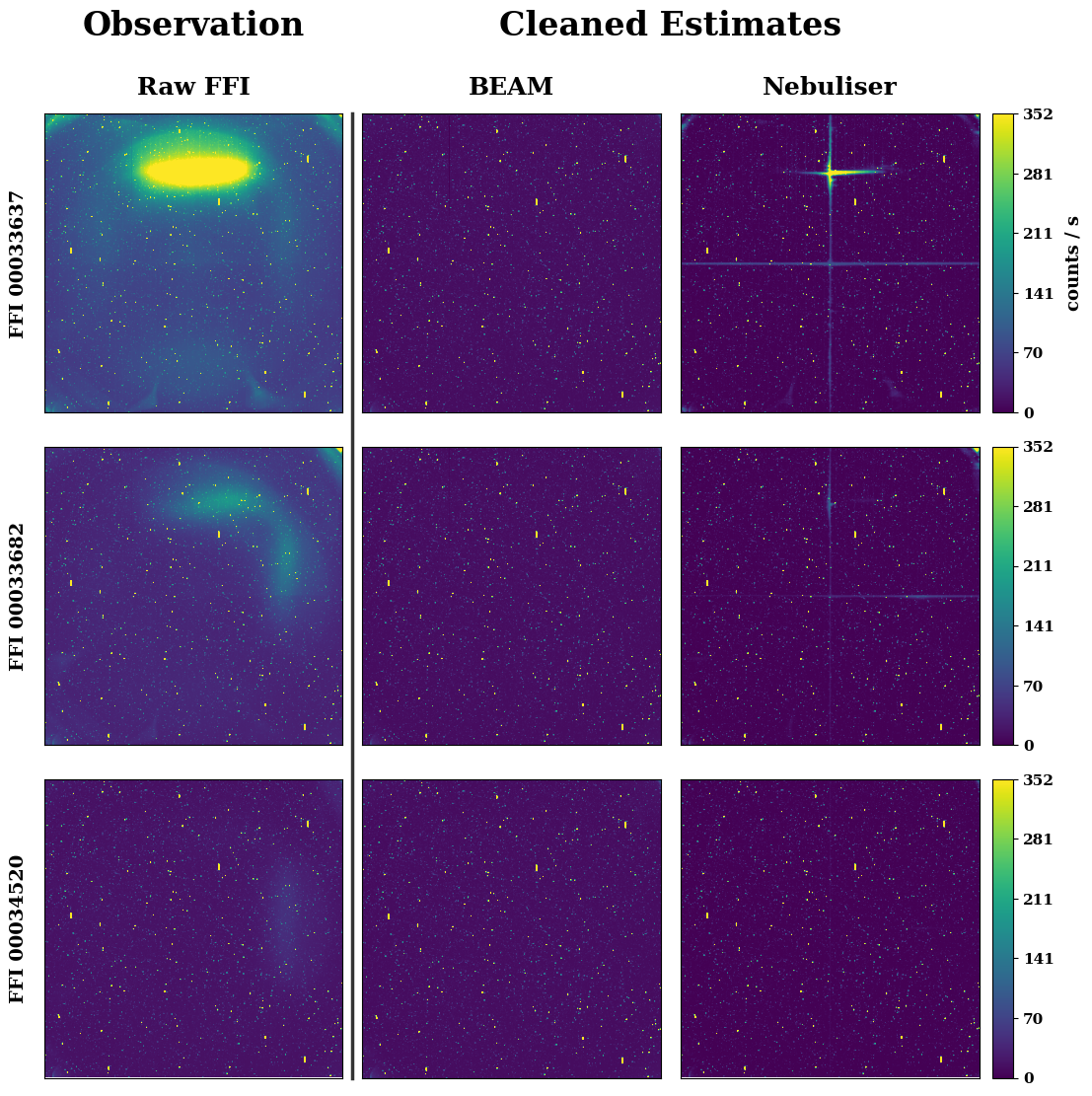}
    \caption{\textbf{Examples of cleaned images.}
    Representative test frames after correction. Nebuliser over-subtracts in some regions and leaves stray-light residuals in others, especially toward the bottom of each frame}
    \label{fig:cleaning_examples}
\end{figure}

\section{Architecture and training}
\label{app:arch}

Both BEAM models share a U-Net backbone \citep{unet} with the configuration listed in Table~\ref{tab:hyperparams}. Training was performed on two NVIDIA A100 GPUs.

\paragraph{Forecasting model.} We train on approximately 120{,}000 median-filtered stray light targets paired with the 12-dimensional geometric descriptor described in Section~\ref{sec:tess} and Appendix~\ref{app:preprocess}. Geometric parameters are encoded with sinusoidal embeddings and injected into the U-Net through a combination of cross-attention and FiLM conditioning \citep{film}. The model is trained with the conditional flow matching objective in Eq.~\ref{eq:flow_loss} along the optimal transport path of Eq.~\ref{eq:ot_path}, using classifier-free dropout \citep{ho2022classifierfreediffusionguidance} on the conditioning vector with probability $0.1$ to enable both conditional and unconditional sampling at inference. At inference, we integrate the learned vector field from $t=0$ to $t=1$ using fourth order Runge-Kutta. We draw 30 independent samples per query geometry and average them to obtain a stable prediction.

\paragraph{Cleaning model.} We train on $256 \times 256$ patches extracted from approximately 25{,}000 below-sunshade TESS frames, which serve as samples from the clean signal distribution $p_S$. The score network is trained via denoising score matching along the variance-preserving path in Eq.~\ref{eq:vp_path}. A small stability bound $\epsilon = 10^{-4}$ is used near $t = 1$ to prevent score blow-up at the data manifold. At inference, we initialize from the median-filtered estimate $\hat{x}_0 = h(y_{\mathrm{obs}})$ and run the Langevin update in Eq.~\ref{eq:langevin_update}.

\begin{table}[h]
\centering
\caption{\textbf{Model and training hyperparameters.}}
\label{tab:hyperparams}
\begin{tabular}{lcc}
\toprule
\textbf{Parameter} & \textbf{Forecasting model} & \textbf{Cleaning model} \\
\midrule
Image size & $256 \times 256$ & $256 \times 256$ \\
Number of features $n_{\mathrm{feat}}$ & 128 & 128 \\
Stability bound $\epsilon$ & --- & $10^{-4}$ \\
Classifier-free dropout probability & 0.1 & --- \\
Channel multipliers & $[1,1,2,2,2]$ & $[1,1,2,2,2]$ \\
Attention layers & $[2,3,4]$ & $[2,3,4]$ \\
Residual blocks per level & 2 & 2 \\
EMA decay $\beta$ & 0.9999 & 0.9999 \\
Optimizer & Adam & Adam \\
Learning rate & $10^{-4}$ & $10^{-4}$ \\
Number of training steps & 195{,}025 & 171{,}620 \\
Training time (hr) & 27.0 & 28.2 \\
\bottomrule
\end{tabular}
\end{table}

\section{Preprocessing details}
\label{app:preprocess}

The forecasting model is trained on approximate stray light targets derived from observed TESS FFIs through three steps: median filter downsampling, background subtraction, and exposure-time scaling.

\paragraph{Median filter downsampling.}
We downsample each $4096 \times 4096$ FFI to $N \times N$ (with $N$ a power of two, $N \leq 4096$) by aggregating non-overlapping $4096/N \times 4096/N$ windows and taking the median within each window. Since stray light is large-scale, typically extending over $500$--$3000$ pixels, the loss of detail at this resolution is minimal. The same step also acts as a low-pass filter that suppresses stellar point sources, leaving an approximation of the underlying stray light field. In our experiments we use $N = 256$.

\paragraph{Background subtraction.}
For each orbit $k$, we compute a background image $X_{\mathrm{BG}}^{(k)}$ by averaging all downsampled FFIs in that orbit where both the Earth and Moon are below the sunshade threshold ($\alpha_{E}^{\mathrm{shade}} \leq -0.0873$ and $\alpha_{M}^{\mathrm{shade}} \leq -0.0873$; see Section~\ref{sec:tess}). Below the sunshade, light from the Earth and Moon is blocked, so $X_{\mathrm{BG}}^{(k)}$ captures the relatively stationary contribution from astrophysical sources within the sector. Subtracting this from a downsampled FFI $X_{\mathrm{DS}}$ isolates the stray light contribution:
\begin{equation}
X_{\mathrm{BGS}} = X_{\mathrm{DS}} - X_{\mathrm{BG}}^{(k)}.
\end{equation}

\paragraph{Exposure-time scaling.}
TESS exposure times vary across the mission ($1800$~s for orbits $11$--$60$, $600$~s for orbits $61$--$118$, and $200$~s for orbits $\geq 118$). To produce comparable targets across orbits, we normalize by exposure time and a constant factor:
\begin{equation}
X_{\mathrm{proc}} = \frac{1}{352\, T_k} X_{\mathrm{BGS}},
\end{equation}
where $T_k$ is the exposure time of orbit $k$. The constant $1/352$ rescales typical stray-light pixel values to be near unity.

\begin{figure}[H]
    \centering
    \includegraphics[width=1.0\linewidth ]{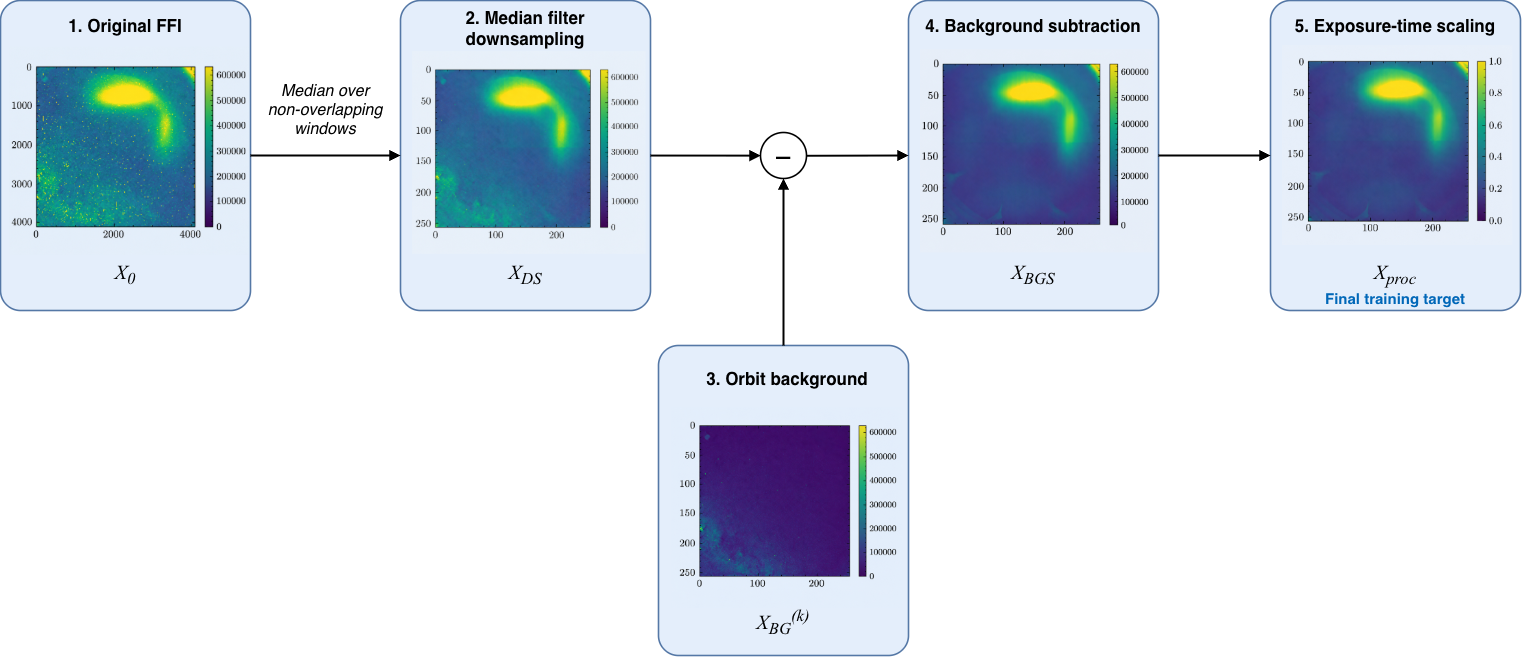}
    \caption{\textbf{Preprocessing pipeline.} $X_0$: original $4096 \times 4096$ FFI. $X_{\mathrm{MF}}$: median-filtered downsample. $X_{\mathrm{BG}}$: per-orbit background image computed from below-sunshade frames. $X_{\mathrm{BGS}}$: background-subtracted image. $X_{\mathrm{proc}}$: final exposure-scaled target used for training.}
    \label{fig:preprocess}
\end{figure}

\section{Cleaning algorithm}
\label{app:cleaning}
 
Algorithm~\ref{alg:annealed} gives the full cleaning procedure used for TESS.

\begin{algorithm}[h]
\caption{BEAM cleaning: annealed Langevin dynamics on a coarse grid}
\label{alg:annealed}
\begin{algorithmic}[1]
\Require observation $y_{\mathrm{obs}}$, classical estimator $h$, score model $s_\phi$
\Statex \hspace{\algorithmicindent}upsampling $U$, downsampling $D$
\Statex \hspace{\algorithmicindent}ladder $t_1<\dots<t_L<1$, steps per level $M$, step sizes $\eta_\ell$
\Ensure noise estimate $\hat{x}$
\State $w \gets D\,h(y_{\mathrm{obs}})$ \Comment{start from the classical estimate}
\For{$\ell = 1,\dots,L$}
    \State $\epsilon \sim \mathcal{N}(0,I)$ \Comment{full resolution, one draw per level}
    \For{$m = 1,\dots,M$}
        \State $u \gets t_\ell\,(y_{\mathrm{obs}} - Uw) + \sqrt{1-t_\ell^{2}}\,\epsilon$ \Comment{residual, noised to level $t_\ell$}
        \State $g \gets t_\ell\,U^\top s_\phi(u,\, t_\ell)$ \Comment{$s_\phi$ applied per patch}
        \State $z \sim \mathcal{N}(0,I)$ \Comment{on the coarse grid}
        \State $w \gets w - \eta_\ell\, g + \sqrt{2\eta_\ell}\,z$
    \EndFor
\EndFor
\State \Return $\hat{x} = Uw$
\end{algorithmic}
\end{algorithm}
 
\section{Notation}
\label{app:notation}

Table~\ref{tab:notation} lists the symbols used in the paper.

\begin{table}[h]
\centering
\caption{Notation.}
\label{tab:notation}
\small
\begin{tabular}{@{}lp{0.74\linewidth}@{}}
\toprule
Symbol & Meaning \\
\midrule
\multicolumn{2}{@{}l}{\textit{Data and noise model}} \\
$y = s + x$ & Additive model: observation $y$, clean signal $s$, structured noise $x$ (Eq.~\ref{eq:additive}) \\
$Y,\ S,\ X$ & Random variables for the observation, signal and noise \\
$y_i$ & Observed training images, containing both signal and noise \\
$s_j$ & Clean signal images, used to train the score model \\
$y_{\mathrm{obs}}$ & A new observation to be cleaned \\
$h$ & Classical noise estimator  \\
$\tilde{x}_i = h(y_i)$ & Approximate noise targets \\
$\theta$ & Metadata that drives the noise (TESS: 12-parameter Earth--Moon geometry) \\
\addlinespace
\multicolumn{2}{@{}l}{\textit{Densities}} \\
$p_S$ & Density of the clean signal \\
$\nabla_s \log p_S(s)$ & Score of the clean signal \\
$p_{Y|X}(y|x)$ & Density of $y$ with the noise fixed at $x$; as a function of $x$, the likelihood \\
$\mathcal{L}(x;y_{\mathrm{obs}})$ & Likelihood of a candidate noise field, $p_S(y_{\mathrm{obs}}-x)$ (Eq.~\ref{eq:likelihood}) \\
$p_X$ & Prior on the noise \\
$p_{X|Y}(x \mid y_{\mathrm{obs}})$ & Posterior over the noise, $\propto p_S(y_{\mathrm{obs}}-x)\,p_X(x)$ \\
$p_{X\mid\theta}$ & Distribution of the noise given metadata $\theta$ \\
\addlinespace
\multicolumn{2}{@{}l}{\textit{Clean-signal score model}} \\
$s_\phi(u_t,t)$ & Score network with parameters $\phi$, for the signal at noise level $t$ \\
$u_t$ & Point on the variance-preserving path, $u_t = t u_1 + \sqrt{1-t^2}\,u_0$ (Eq.~\ref{eq:vp_path}); in Algorithm~\ref{alg:annealed}, $u$ is the residual noised to this form \\
$u_1,\ u_0$ & Clean signal patch; standard Gaussian sample \\
$t$ & Path time in $[0,1]$ for both paths; $t=1$ is data, $t=0$ is Gaussian noise \\
\addlinespace
\multicolumn{2}{@{}l}{\textit{Langevin refinement}} \\
$\hat{x}_0,\ \hat{x}_k,\ \hat{x}$ & Initial estimate $h(y_{\mathrm{obs}})$; estimate after $k$ steps; final estimate \\
$\tau,\ W_\tau$ & Continuous Langevin time; standard Wiener process \\
$\eta,\ \eta_\ell$ & Step size; step size at level $\ell$ \\
$k,\ K$ & Step index; total number of steps \\
$z_k$ & Gaussian noise injected at each step (on the coarse grid for TESS) \\
$t_1<\dots<t_L$ & Annealing ladder of noise levels, indexed by $\ell$; $t_1$ is the initial noise level \\
$L,\ M$ & Number of levels; Langevin steps per level ($K = LM$) \\
$\epsilon$ & Gaussian noise added to the residual at each level (full resolution, one draw per level) \\
\addlinespace
\multicolumn{2}{@{}l}{\textit{Coarse grid}} \\
$w,\ \hat{w}$ & Stray light on the coarse grid, the quantity sampled for TESS; its estimate \\
$U$ & Upsampling from the coarse grid to full resolution, so $x = Uw$; $U^\top$ maps full-resolution gradients back to the coarse grid \\
$D$ & Downsampling to the coarse grid, used to initialize $w$ \\
\addlinespace
\multicolumn{2}{@{}l}{\textit{Forecasting model}} \\
$v_\psi(x_t,t,\theta)$ & Velocity network with parameters $\psi$ \\
$x_t$ & Point on the optimal transport path, $x_t = t x_1 + (1-t)x_0$ (Eq.~\ref{eq:ot_path}) \\
$x_1,\ x_0$ & Approximate noise target; Gaussian sample (not the initial estimate $\hat{x}_0$) \\
$\mathcal{L}_{\mathrm{flow}}$ & Flow matching loss (Eq.~\ref{eq:flow_loss}) \\
$p_t(x_t \mid \theta)$ & Marginal of the path at time $t$ \\
\addlinespace
\multicolumn{2}{@{}l}{\textit{TESS geometry}} \\
$\phi,\ \alpha,\ d$ & Azimuth, elevation, distance \\
$(\cdot)_E,\ (\cdot)_M$ & Earth, Moon \\
$(\cdot)^{\mathrm{shade}},\ (\cdot)^{\mathrm{cam}}$ & Relative to the sunshade, camera \\
\bottomrule
\end{tabular}
\end{table}

\newpage

\section{Algorithm~\ref{alg:annealed} Parameter Ablations}
We conducted ablations on the base step size ($\eta_0$), the number of steps per noise level ($M$), the number of noise levels ($L$), the initial noise level ($t_1$), and the spacing of the noise ladder. We took the 15 highest-glare cadences as $y_{\mathrm{obs}}$ and ran them through the cleaning pipeline under varying configurations, then performed aperture photometry on 3{,}001 stars in each frame. We report the median bias relative to the TESS Input Catalog (TIC) flux, and the MAD, in e/s. These values informed the parameters used in our results. Specifically, we use $t_1 = 0.7$, $\eta_0 = 10^{-5}$, a geometrically spaced noise ladder, and 500 total Langevin steps in Algorithm~\ref{alg:annealed}
 
\begin{table}[t]
  \centering
  \small
  \begin{minipage}[t]{0.48\linewidth}
    \centering
    \caption{Initial noise level $t_1$.}
    \label{tab:abl-t1}
    \begin{tabular}{lrr}
      \toprule
      $t_1$ & Bias (e/s) & MAD (e/s) \\
      \midrule
      $0.6$         & $-89.1$ & $348.3$ \\
      $0.7$ (fixed) & $-51.5$ & $41.2$  \\
      $0.85$        & $-46.2$ & $51.9$  \\
      $0.95$        & $-45.8$ & $46.6$  \\
      \bottomrule
    \end{tabular}
  \end{minipage}\hfill
  \begin{minipage}[t]{0.48\linewidth}
    \centering
    \caption{Base step size $\eta_0$.}
    \label{tab:abl-eta}
    \begin{tabular}{lrr}
      \toprule
      $\eta_0$ & Bias (e/s) & MAD (e/s) \\
      \midrule
      $1 \times 10^{-5}$         & $-42.9$ & $19.5$  \\
      $3 \times 10^{-5}$         & $-38.3$ & $22.0$  \\
      $1 \times 10^{-4}$ (fixed) & $-51.5$ & $41.2$  \\
      $3 \times 10^{-4}$         & $-37.6$ & $166.3$ \\
      \bottomrule
    \end{tabular}
  \end{minipage}
 
  \vspace{1em}
 
  \begin{minipage}[t]{0.48\linewidth}
    \centering
    \caption{Steps per level ($M$) $\times$ noise levels ($L$).}
    \label{tab:abl-ml}
    \begin{tabular}{lrr}
      \toprule
      $M \times L$ & Bias (e/s) & MAD (e/s) \\
      \midrule
      $50 \times 20$          & $-44.9$ & $40.5$ \\
      $100 \times 10$ (fixed) & $-51.5$ & $41.2$ \\
      $200 \times 5$          & $-51.5$ & $35.7$ \\
      \bottomrule
    \end{tabular}
  \end{minipage}\hfill
  \begin{minipage}[t]{0.48\linewidth}
    \centering
    \caption{Total step budget ($M = 100$ fixed).}
    \label{tab:abl-budget}
    \begin{tabular}{lrr}
      \toprule
      $L$ ($ML$) & Bias (e/s) & MAD (e/s) \\
      \midrule
      $5$ ($500$)           & $-41.1$ & $24.0$ \\
      $10$ ($1000$) (fixed) & $-51.5$ & $41.2$ \\
      $20$ ($2000$)         & $-57.6$ & $74.2$ \\
      \bottomrule
    \end{tabular}
  \end{minipage}
 
  \vspace{1em}
 
  \begin{minipage}[t]{0.48\linewidth}
    \centering
    \caption{Noise ladder spacing.}
    \label{tab:abl-ladder}
    \begin{tabular}{lrr}
      \toprule
      Ladder & Bias (e/s) & MAD (e/s) \\
      \midrule
      Linear (fixed) & $-51.5$ & $41.2$ \\
      Geometric      & $-35.1$ & $21.0$ \\
      \bottomrule
    \end{tabular}
  \end{minipage}
\end{table}

\section{CNN baseline}
\label{app:cnn}
 
The CNN baseline is a deterministic decoder from the orbital geometry to the stray-light image, summarized in Table~\ref{tab:cnn}.
 
\begin{table}[h]
  \centering
  \small
  \caption{CNN baseline architecture and training.}
  \label{tab:cnn}
  \begin{tabular}{l>{\raggedright\arraybackslash}p{0.68\linewidth}}
    \toprule
    Component & Details \\
    \midrule
    Conditioning MLP & $12 \to 512 \to 512 \to 4096$, GELU after the first two layers; reshaped to $256 \times 4 \times 4$ \\
    Upsampling trunk & 6 blocks, each a bilinear $2\times$ upsample followed by a conv block; $4 \times 4 \to 256 \times 256$ \\
    Conv block & Two $3 \times 3$ convolutions, each followed by GroupNorm (8 groups) and GELU \\
    Channels & $256 \to 128 \to 64$, then $64$ for the remaining four blocks \\
    Output head & $1 \times 1$ convolution, $64 \to 1$, no activation or normalization \\
    Training & MSE loss, no time input; otherwise identical to the flow model (steps, camera, orbits, train/test split, conditioning) \\
    \bottomrule
  \end{tabular}
\end{table}

\end{document}